\documentclass[10pt,twocolumn,letterpaper]{article}

\usepackage[pagenumbers]{cvpr}

\usepackage{cuted}
\usepackage{caption}

\newcommand{\methodname}[1]{{{\textit{GenDynA}}}}

\definecolor{cvprblue}{rgb}{0.21,0.49,0.74}
\usepackage[breaklinks,colorlinks,allcolors=cvprblue]{hyperref}

\title{GenDynA: Generating 4D Surface Dynamics for Static Avatars from Video Diffusion Priors}
\hypersetup{pdftitle={GenDynA: Generating 4D Surface Dynamics for Static Avatars from Video Diffusion Priors}}

\author{%
Heming Zhu$^{1*}$\quad
Jianchun Chen$^{1*}$\quad
Daoye Wang$^{2}$\quad
Xu Chen$^{2}$\quad
Alexandros Lattas$^{3}$\\
Paulo Gotardo$^{2}$\quad
Thabo Beeler$^{2}$\quad
Christian Theobalt$^{1,4}$\quad
Marc Habermann$^{1}$\\[0.4em]
{\normalsize $^1$Max Planck Institute for Informatics, Saarland Informatics Campus\quad
$^2$Google, Switzerland\quad
$^3$Google, UK}\\
{\normalsize $^4$Saarbr\"ucken Research Center for Visual Computing, Interaction and Artificial Intelligence}%
}

\begin{document}
\maketitle
\preCutedStrip{\vskip -27pt}%
\begin{strip}
\centering
\includegraphics[width=\linewidth]{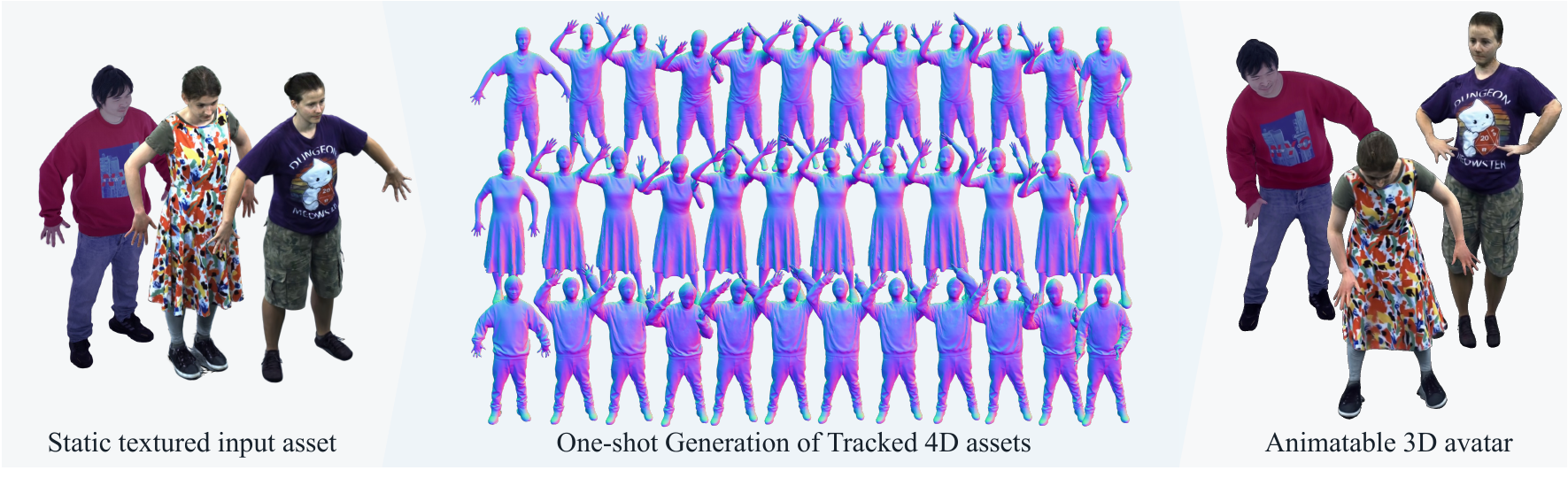}
\captionsetup{hypcap=false}
\captionof{figure}{
\textbf{Overview of \methodname{}}. Starting from a static textured input asset, we first utilize video diffusion models as a surrogate performance capture to generate spatially and temporally consistent tracked 4D assets in a single shot. We then use these reconstructed sequences to train an animatable 3D avatar capable of rendering high-fidelity clothing dynamics and appearance.
}
\captionsetup{hypcap=true}
\label{fig:teaser}%
\vspace{-.5em}
\end{strip}

{\renewcommand{\thefootnote}{}%
\footnotetext{$^*$\,Equal contribution.}%
\footnotetext{Project page: \href{https://vcai.mpi-inf.mpg.de/projects/GenDyna}{\textcolor{magenta}{\nolinkurl{vcai.mpi-inf.mpg.de/projects/GenDyna}}}}}
\begin{abstract}
\par
\vspace{-12pt}
Creating photorealistic animatable avatars with natural clothing dynamics typically requires calibrated multi-view studio capture of the subject performing diverse motions, which severely limits their large-scale deployment.
Recent generalizable avatar creation and monocular avatar capture methods reduce this cost, yet recovering detailed motion-dependent clothing deformations remains challenging, especially for loose garments and large movements.
We present \methodname{}, which learns a dynamic and animatable avatar from a static textured template reconstructed from rest-pose images, without additional subject-specific performance capture.
Our key idea is to gather spatially and temporally consistent 4D performances of the target character across diverse motions, entirely from video-generation models.
Given a template character in a rest pose, we combine a motion-driven video diffusion model with a view-interpolation video diffusion model to synthesize identity-preserving videos of diverse motions across many viewpoints with synchronized poses.
Since the generated videos are not perfectly 3D-consistent, we register the template mesh to the generated performances using correspondence-guided coarse alignment and normal-based surface refinement to recover a spatially and temporally consistent surface.
The tracked 4D human sequences then serve as supervision for our neural animatable avatar, which learns highly detailed motion-dependent geometry.
Finally, we use a neural deferred renderer to synthesize photorealistic images of the tracked avatar.
Experiments show that our method captures highly dynamic clothing, including challenging outfits such as dresses, and outperforms existing single-shot avatar creation baselines.
\end{abstract}

\vspace{-12pt}
\section{Introduction}
\label{sec:intro}
\par
Photorealistic and physically accurate digital humans, which map skeletal motion to the dynamic geometry and appearance of a clothed person, play a central role in human-robot interaction~\cite{puig2024habitat}, telepresence~\cite{remelli2022drivable}, virtual and augmented reality~\cite{chen2026egorelight,zhu2026mua}, and film production~\cite{philip2025detail}.
Faithfully reproducing clothing dynamics is essential to overcoming the uncanny valley for human observers.
Capturing and modeling these dynamics is equally important for training robot policies that interact with real humans, where even a slight mismatch between a person's geometry and the robot's perception of it can lead to catastrophic failure.
\par
State-of-the-art methods~\cite{habermann2021real, bagautdinov2021driving, zheng2023avatarrex, li2024animatablegaussians, Pang_2024_CVPR, steiner2026autoregressive, zhu2026ultra} learn person-specific avatars from calibrated multi-view videos of the subject, capturing and synthesizing high-fidelity appearance and surface dynamics.
However, these approaches require a dedicated multi-view studio capture of the subject performing a wide variety of motions, together with a person-specific template rigged by skilled artists.
Such a procedure is costly, time-consuming, and difficult to scale, which raises the question: \textit{can we generate a high-fidelity dynamic avatar with surface dynamics and photorealistic appearance from rest-pose images of the subject, without additional person-specific performance capture?}
\par
To create generalizable full-body human avatars, recent 3D reconstruction models~\cite{qiu2025lhm,qiu2025lhm++} learn static human priors from large-scale 3D, multi-view, or video data that support skinning-only deformations.
Although recent extensions~\cite{li2026large,kwon2026dynaavatar} add motion-dependent deformations, detailed dynamics modeling remains an open challenge.
Training the avatar model on monocular video is another option~\cite{guo2023vid2avatar,moon2024expressive,qian20243dgs,hu2024gaussianavatar,shi2025hrm,tiruneh2026flexiavatar}, but suffers from occlusions and is limited to poses that were actually captured.
Instead, video diffusion models~\cite{blattmann2023stable,wan2025wan,minimax2026h3} have learned rich priors of human motion and appearance and can serve as a promptable data generator~\cite{sim2025persona}.
Recent works even generate multi-view human videos~\cite{lu2025gas,sun2026ani3dhuman,shao2024360,cheng2026flex4dhuman,jin20264danyone},  demonstrating the potential of video diffusion models as a source of training data for 4D humans.
However, we found that small cross-view errors and inconsistencies remain.
This motivates us to recover spatio-temporally consistent 4D performances of the target character from imperfect generated videos and use them to learn an animatable avatar.
\par
In this paper, we propose \methodname{}, which starts from a static textured template and treats video generation models as a surrogate for person-specific dynamic capture, learning a photorealistic dynamic human avatar from consistent 4D tracking of generated videos.
This requires the videos to be synchronized in pose and viewpoint, while preserving the subject's identity across clips of different motions.
To this end, we design a two-stage video generation pipeline: a motion-driven image animation model~\cite{minimax2026h3} first animates rest-pose renderings of the template character from a few sparse viewpoints to preserve identity across clips, and a view-interpolation video diffusion model~\cite{jin20264danyone} then generates dense, pose- and view-synchronized multi-view videos.
Nevertheless, even the dense multi-view videos (\eg, from 4DAnyone~\cite{jin20264danyone}) are not perfectly 3D-consistent, so conventional multi-view reconstruction from the generated frames produces severe floaters and ghosting artifacts.
Our key insight is that a shared 3D template provides a geometric prior for reconciling inconsistencies across generated views.
We first align the template using 2D correspondences and reconstructed geometry, then refine its surface using estimated normals.
Together, these stages recover spatially and temporally coherent 4D performances while preserving dense surface correspondences across generated clips.
The tracked 4D performances then supervise a dynamic and animatable avatar that models highly detailed motion-dependent geometry with dense per-texel deformations and dynamic normal maps.
For appearance modeling, instead of learning a dynamic texture from imperfectly aligned multi-view images, we treat each generated frame as an independent monocular observation to supervise a neural deferred renderer that maps image-based estimates of albedo and surface normals to the observed pixel colors.
At inference time, the renderer uses a static albedo atlas and predicted normals rasterized from the shared avatar surface to synthesize photorealistic images from novel views.

\par
In summary, our technical contributions are as follows:
\begin{itemize}
    \item A video generation framework that combines a motion-driven image animation model with a view-interpolation video diffusion model, synthesizing identity-preserving, pose- and view-synchronized multi-view videos.
    \item A template-based non-rigid registration that combines correspondence-guided coarse alignment with normal-based surface refinement to recover 4D performances from geometrically inconsistent generated videos.
    \item We distill the tracked performances into an animatable avatar that combines detailed motion-dependent surface deformations with neural deferred rendering, enabling novel-motion animation and novel-view rendering without video generation at inference time.
\end{itemize}

\section{Related Work}
\label{sec:related}
\par
\paragraph{Person-specific Animatable Avatars.}
\label{sec:related_person_specific}
\par
\leavevmode{Person-specific animatable avatars support the animation and photorealistic rendering of a particular person from driving motion sequences and have been extensively studied using captured multi-view videos.
Early approaches~\cite{habermann2021real,bagautdinov2021driving,peng2021neural,liu2021neural} represent deforming geometry as motion-dependent vertex offsets on a template mesh or a parametric human model such as SMPL~\cite{loper2023smpl}, and model shading with motion-dependent textures, attached neural radiance fields~\cite{mildenhall2020nerf}, or volumetric primitives~\cite{lombardi2021mixture}.
With the advent of 3D Gaussian Splatting~\cite{kerbl20233d}, recent works attach Gaussian primitives to the UV texture space of a deformable template~\cite{Pang_2024_CVPR,li2024animatablegaussians,hu2024gaussianavatar}, which allows efficient 2D convolutional networks to predict pose-dependent appearance and yields unprecedented fidelity with real-time rendering.
Other works extend animatable avatars to multi-layer clothing~\cite{xiang2021modeling,xiang2023drivable}, expressive face and hand control~\cite{zheng2023avatarrex,moon2024expressive}, high-resolution rendering~\cite{zhu2026ultra}, pose-ambiguous appearance dynamics~\cite{steiner2026autoregressive}, relightability~\cite{wang2025relightable}, and efficient deployment on mobile devices~\cite{zhu2026mua}.
Despite the capabilities of state-of-the-art full-body animatable avatars, the biggest obstacle to their large-scale deployment is the cost of multi-view studio capture.
Following the success of facial avatars created from phone scans~\cite{cao2022authentic}, several works~\cite{moon2024expressive,guo2023vid2avatar,shi2025hrm,tiruneh2026flexiavatar} use monocular or handheld capture to reduce this cost.
HRM$^2$Avatar~\cite{shi2025hrm}, for example, reconstructs garment meshes and learns clothing deformation from monocular video.
Nevertheless, limited viewpoints leave deformations in occluded regions difficult to constrain.
We generate human performance videos with synchronized poses across diverse viewpoints to learn clothing dynamics without requiring subject-specific multi-view performance capture.
\par
\paragraph{Diffusion-based Human Video Generation.}
\label{sec:related_video_diffusion}
\par
Diffusion models have achieved remarkable quality in image~\cite{rombach2022high} and video synthesis~\cite{blattmann2023stable,wan2025wan,minimax2026h3}.
Human image animation methods extend image diffusion models with temporal layers to animate a reference image, conditioned on driving 2D skeletons~\cite{hu2024animate}, DensePose maps~\cite{xu2024magicanimate}, or rendered SMPL depth, normal, and semantic maps~\cite{zhu2024champ}.
More recent works~\cite{zhang2024mimicmotion,wang2025unianimate,cheng2025wan,wang2026wan} use pre-trained video diffusion models to further improve temporal coherence, motion fidelity, and identity preservation, and even enable viewpoint control~\cite{wang2026wan}.
Lacking an underlying 3D representation, these models cannot guarantee 3D consistency across viewpoints, which prevents video diffusion-based avatars from achieving free-viewpoint rendering.
Other works extend video diffusion to generate multiple viewpoints from a single image~\cite{shao2024360,lu2025gas,sun2026ani3dhuman} or a monocular video~\cite{cheng2026flex4dhuman,jin20264danyone}, with outputs that can be lifted to 4D Gaussians to replay the human performance.
However, even these state-of-the-art methods cannot guarantee 3D consistency, leaving visible artifacts in the reconstructed 4D Gaussians.
We therefore use video diffusion to generate human performance training data and learn a 3D-consistent animatable avatar that can be driven by novel motions without further inference-time generation.
\par
\paragraph{Generalizable Human Avatar Creation.}
\label{sec:related_generalizable}
\par
Generalizable human avatar creation aims to recover a 3D human from a single or a few images by leveraging priors learned from large-scale data.
Early methods focus on reconstructing static clothed human geometry from a single image with pixel-aligned implicit functions~\cite{saito2019pifu} and improving its robustness to challenging poses~\cite{xiu2022icon,xiu2023econ}.
To complete the geometry and color texture of unobserved regions, subsequent works hallucinate novel views with diffusion models and reconstruct a 3D human from them by training a feed-forward network~\cite{ho2024sith}, coupling 3D reconstruction with multi-view diffusion sampling~\cite{xue2024human}, or inverting a universal avatar prior~\cite{dong2025moga,guo2025vid2avatarpro}.
In parallel, large reconstruction models~\cite{zhuang2025idol,qiu2025lhm,qiu2025lhm++} directly predict static 3D Gaussian avatars from one or a few images in a feed-forward pass by leveraging large-scale 2D/3D human data.
Large-scale Codec Avatars~\cite{li2026large} extends this paradigm with learned deformations for loose garments, while DynaAvatar~\cite{kwon2026dynaavatar} uses motion history to predict motion-dependent Gaussian deformations from a single image.
A third line of work~\cite{sim2025persona, qiu2025anigs} fits animatable avatars to images or videos generated by video diffusion models.
Although PERSONA supports pose-driven clothing deformations, it reports limitations in motion-dependent dynamics and fine clothing wrinkles~\cite{sim2025persona}.
Like this third line of work, we generate videos spanning diverse viewpoints and poses; our method then tracks a spatially and temporally consistent 3D shape across the 3D-inconsistent videos to capture natural, highly dynamic clothing deformations, including those of challenging outfits such as dresses.

\section{Method}
\label{sec:method}
Given a static, textured template of a human, our goal is to create a photorealistic avatar purely learned from generated videos while synthesizing natural, motion-dependent clothing dynamics.
Next, we introduce our data assumptions (\cref{sec:method_data}) and our two-stage video generation pipeline for producing rich, motion-aware clothing dynamics (\cref{sec:method_generation}).
We then describe how to track these performances to recover a consistent 4D surface from the view-inconsistent generated videos (\cref{sec:method_tracking}).
Finally, we elaborate on how to learn a dynamic and animatable avatar from the tracked performances (\cref{sec:method_avatar}), with a neural deferred renderer trained on the generated videos (\cref{sec:method_renderer}).

\begin{figure*}[t]
\centering
\includegraphics[width=\linewidth]{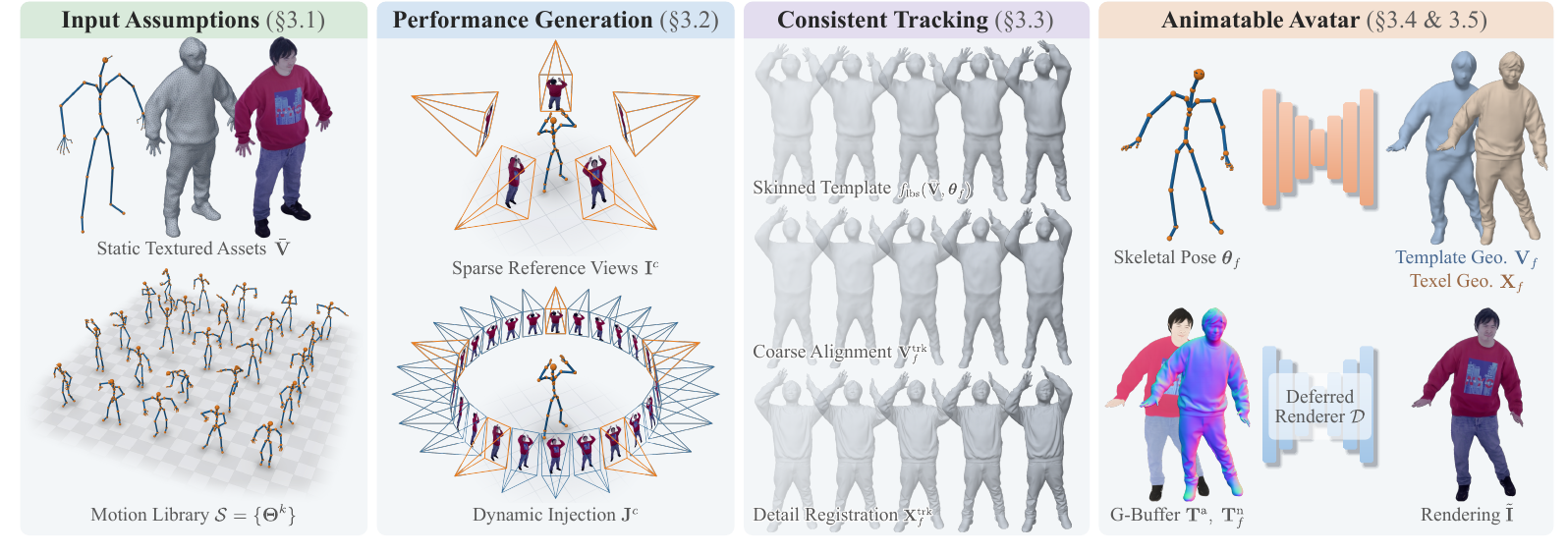}
\caption{
\textbf{Pipeline Overview}.
Given a static textured asset $\bar{\mathbf{V}}$ and a motion library $\mathcal{S}$ (\cref{sec:method_data}), we first animate the asset from a few sparse reference views $\mathbf{I}^c$ with MiniMax H3 and propagate their expressive clothing dynamics to dense views $\mathbf{J}^c$ via dynamic injection into 4DAnyone (\cref{sec:method_generation}). To reconcile the remaining cross-view inconsistencies, we register the skinned template to the generated videos through coarse alignment and fine-grained detail registration, recovering a temporally consistent 4D surface with detailed wrinkles (\cref{sec:method_tracking}). Finally, the tracked meshes supervise an animatable avatar that maps the skeletal pose $\boldsymbol{\theta}_f$ to template and texel geometry $\mathbf{V}_f$ and $\mathbf{X}_f$, whose G-buffer is shaded into photorealistic images $\tilde{\mathbf{I}}$ by a neural deferred renderer $\mathcal{D}$ (\cref{sec:method_avatar,sec:method_renderer}).
}
\vspace{-1em}
\label{fig:pipeline}
\end{figure*}

\subsection{Data Assumption}
\label{sec:method_data}
We assume a static textured template mesh $\bar{\mathbf{V}} \in \mathbb{R}^{N \times 3}$ of the subject in a rest pose, which can be obtained by various means, including reconstruction from static multi-view image captures~\cite{toussaint2025probesdf}, single-view human reconstruction~\cite{qiu2025lhm}, or generalizable image-to-3D generation models~\cite{xiang2026native, lai2025hunyuan3d25highfidelity3d}.
The template is annotated with the SMPL-X~\cite{pavlakos2019expressive} shape $\boldsymbol{\beta}$ and rest pose $\bar{\boldsymbol{\theta}}$ from multi-view MAMMA landmarks~\cite{velasquez2026mamma}.
Following Li et al.~\cite{li2024animatablegaussians}, we transfer SMPL-X skinning weights to the template via volumetric weight diffusion ~\cite{baran2007automatic} for both loose- and tight-fitting garments.

Moreover, we compiled a shared library $\mathcal{S} = \{\boldsymbol{\Theta}^k\}_{k=1}^{K}$ of driving motion sequences for all subjects, covering activities such as walking, running, and dancing, where each sequence $\boldsymbol{\Theta}^k = \{\boldsymbol{\theta}^k_f\}_{f=1}^{T}$ consists of per-frame SMPL-X poses.
The shared library contains 34 sequences sampled from an open-source performance capture dataset~\cite{zhu2026ultra} and 46 sequences generated from text prompts using Kimodo~\cite{rempe2026kimodo}, with each sequence spanning $T = 110$ frames.
Specifically, to generate training videos for each subject, we prepend a 10-frame linear  transition from the subject's rest pose $\bar{\boldsymbol{\theta}}$ to the first pose $\boldsymbol{\theta}^k_1$ of each shared motion sequence $\boldsymbol{\Theta}^k$, so that the initial pose of each driving motion aligns with the subject's textured template.

\subsection{Motion-driven Multi-view Generation}
\label{sec:method_generation}
Next, we describe how we generate multi-view performance videos of a subject given only its static textured template $\bar{\mathbf{V}}$ and the driving motion sequences $\mathcal{S}$.

\noindent\textbf{Vanilla Setting (MiniMax H3).} Among the existing open-source human video generation models, MiniMax H3~\cite{minimax2026h3} produces high-quality monocular videos that generally follow the driving motion and camera viewpoint, while faithfully preserving the identity of the subject and synthesizing photorealistic clothing dynamics and wrinkle details.
Therefore, a vanilla solution is to directly adopt MiniMax H3 to generate a monocular video separately for each viewpoint $c$ under a given driving motion sequence $\boldsymbol{\Theta} \in \mathcal{S}$.
This can be achieved by feeding MiniMax H3 with the renderings $\bar{\mathbf{I}}^{c}$ of the subject's static textured template $\bar{\mathbf{V}}$ and the clay-shaded renderings $\hat{\mathbf{I}}^{c}_f$ of the posed SMPL-X body under $\boldsymbol{\theta}_f$, both from viewpoint $c$:
\begin{equation}
\{\mathbf{I}^{c}_f\}_{f=1}^{T} = \mathrm{H3}\big(\bar{\mathbf{I}}^{c}, \{\hat{\mathbf{I}}^{c}_f\}_{f=1}^{T}\big),
\label{eq:h3}
\end{equation}
where $\mathbf{I}^{c}_f$ denotes the generated frame $f$ of viewpoint $c$.
However, since this approach generates each view independently, it suffers from multi-view inconsistency, leading to noticeable degradation on the reconstructed geometry.

\noindent\textbf{Vanilla Setting (4DAnyone).} To address this lack of multi-view consistency, one can adopt 4DAnyone~\cite{jin20264danyone}, which takes the monocular frontal human performance video $\{\mathbf{I}^{c_0}_f\}_{f=1}^{T}$ generated by MiniMax H3 as input and synthesizes more view-consistent multi-view videos $\{\mathbf{J}^{c}_f\}_{f=1}^{T}$ for multiple viewpoints $c$.
More specifically, given the frontal video $\{\mathbf{I}^{c_0}_f\}_{f=1}^{T}$, it first hallucinates the videos $\{\tilde{\mathbf{J}}^{c}_f\}_{f=1}^{T}$ of four predefined reference viewpoints $c \in \mathcal{C}_r$.
The four reference videos $\{\tilde{\mathbf{J}}^{c}_f\}_{f=1}^{T}$ are then packed at half resolution into a single token grid, which is fed into the view interpolation stage together with the frontal video and the camera parameters $\boldsymbol{\pi}^{c}$ to generate the dense-view videos:
\begin{equation}
\footnotesize
\{\mathbf{J}^{c}_{1:T}\}_{c \in \mathcal{C}_d} = \mathrm{4DA}\big(\mathbf{I}^{c_0}_{1:T},\ \mathrm{Pack}(\{\tilde{\mathbf{J}}^{c}_{1:T}\}_{c \in \mathcal{C}_r}),\ \{\boldsymbol{\pi}^{c}\}_{c \in \mathcal{C}_d}\big).
\label{eq:4danyone}
\end{equation}
\normalsize
Although 4DAnyone improves multi-view consistency compared to the vanilla MiniMax H3 through the cross-view attention, it still does not guarantee perfect multi-view consistency (as shown in the reconstruction results in \cref{sec:exp_ablation}).
Moreover, since the remaining views are hallucinated from the frontal view, it tends to produce blurry details with less motion-aware clothing deformations than the MiniMax H3-generated results.
This also leads to degraded fidelity in the subsequent view interpolation stage.

\noindent\textbf{Dynamic Injection (Ours).} To further enhance the motion-aware clothing deformations and preserve finer details, we propose a dynamic injection strategy that incorporates the dynamics of the MiniMax H3-generated videos into the 4DAnyone pipeline.
More specifically, rather than solely relying on the reference videos $\tilde{\mathbf{J}}^{c}_{1:T}$ hallucinated by 4DAnyone, we inject more expressive clothing dynamics by replacing them with the MiniMax H3-generated videos $\mathbf{I}^{c}_{1:T}$ (\cref{eq:h3}) of the same viewpoints $c \in \mathcal{C}_r$:
\begin{equation}
\footnotesize
\{\mathbf{J}^{c}_{1:T}\}_{c \in \mathcal{C}_d} = \mathrm{4DA}\big(\mathbf{I}^{c_0}_{1:T},\ \mathrm{Pack}(\{\mathbf{I}^{c}_{1:T}\}_{c \in \mathcal{C}_r}),\ \{\boldsymbol{\pi}^{c}\}_{c \in \mathcal{C}_d}\big).
\label{eq:injection}
\end{equation}

\subsection{Consistent Performance Tracking}
\label{sec:method_tracking}

Although our motion-driven multi-view performance generation with dynamic injection (\cref{sec:method_generation}) produces dense-view videos $\{\mathbf{J}^{c}_{1:T}\}_{c \in \mathcal{C}_d}$ with expressive motion-aware clothing dynamics and improved cross-view consistency, these videos are still not as 3D-consistent as those from a calibrated and synchronized multi-view capture setup.
As a result, the finer surface details are either corrupted or missing if directly reconstructed from this multi-view footage (\cref{sec:exp_ablation}).
To this end, we propose a dedicated two-stage surface tracking pipeline that captures the finest wrinkle details from the generated videos and yields a temporally consistent 4D mesh sequence $\{\mathbf{X}^\mathrm{trk}_f\}_{f=1}^{T}$ as the asset for the subsequent avatar training (\cref{sec:method_avatar}).

\noindent\textbf{Coarse Alignment.} We first align the skinned template mesh $\mathbf{V}^\mathrm{trk}_f$ with the multi-view generated video.
Specifically, we optimize the canonical per-vertex deformation $\mathbf{D}_f$ on top of the skinned template mesh $\bar{\mathbf{V}}$ with a hybrid supervision combining geometric and image-based correspondence cues:
\begin{equation}
\footnotesize
\begin{aligned}
&\min_{\mathbf{D}_f}\ \lambda_\mathrm{cham}\mathcal{L}_\mathrm{cham} + \lambda_\mathrm{corr}\mathcal{L}_\mathrm{corr} + \lambda_\mathrm{lap}\mathcal{L}_\mathrm{lap}, \\
&\text{with}\quad \mathbf{V}^\mathrm{trk}_f = f_\mathrm{lbs}\big(\bar{\mathbf{V}}^\mathrm{trk}_f,\ \boldsymbol{\theta}_f\big) = f_\mathrm{lbs}\big(\bar{\mathbf{V}} + \mathbf{D}_f,\ \boldsymbol{\theta}_f\big),
\end{aligned}
\label{eq:coarse}
\end{equation}
where $\mathcal{L}_\mathrm{cham}$ denotes the chamfer distance between $\mathbf{V}^\mathrm{trk}_f$ and the multi-view reconstruction~\cite{toussaint2025probesdf} $\mathbf{M}_f$ from the 4DAnyone frames $\{\mathbf{J}^{c}_f\}_{c \in \mathcal{C}_d}$, $\mathcal{L}_\mathrm{lap}$ denotes the Laplacian mesh regularization.
$\mathcal{L}_\mathrm{corr}$ denotes the correspondence-based supervision proposed by Zhu et al.~\cite{zhu2026ultra}, which has been shown to be more robust against shading and appearance variations than differentiable rendering.
Specifically, for each view $c \in \mathcal{C}_d$, we first establish 2D correspondences between the generated frame $\mathbf{J}^{c}_f$ and the static texture rendering $\mathbf{S}^{c}_f$ of the template mesh with CoTracker3~\cite{karaev2025cotracker3}.
The corresponding pixel of each vertex $\mathbf{v}_{f,i}$ of $\mathbf{V}^\mathrm{trk}_f$ can then be lifted onto the 4DAnyone reconstruction $\mathbf{M}_f$, and the median over the valid views serves as its 3D target $\mathbf{t}_{f,i}$:
\begin{equation}
\mathcal{L}_\mathrm{corr} = \frac{1}{|\mathcal{T}_f|}\sum_{i\in\mathcal{T}_f}\big\|\mathbf{v}_{f,i} - \mathbf{t}_{f,i}\big\|_2,
\label{eq:corr_loss}
\end{equation}
where $\mathcal{T}_f$ denotes the vertices with a valid target.
Through the coarse alignment, we obtain a smooth and temporally coherent template mesh sequence $\{\mathbf{V}^\mathrm{trk}_f\}_{f=1}^{T}$ that captures the overall body and clothing shape of the subject and stays in correspondence with the generated videos.

\noindent\textbf{Fine-Grained Detail Registration.}
While the coarse alignment stage captures the overall body and clothing shape, it misses the fine wrinkle details in the generated videos.
Therefore, we propose a registration approach that learns the finest wrinkle and local clothing deformations as per-texel offsets $\boldsymbol{\delta}^\mathrm{geo}_f$ on top of the tracked template mesh $\mathbf{V}^\mathrm{trk}_f$:
\begin{equation}
\mathbf{X}^\mathrm{trk}_f = f_\mathrm{lbs}\big(\mathcal{B}(\bar{\mathbf{V}}^\mathrm{trk}_f) + \boldsymbol{\delta}^\mathrm{geo}_f,\ \boldsymbol{\theta}_f\big),
\label{eq:track_texel}
\end{equation}
where $\mathbf{X}^\mathrm{trk}_f$ denotes the tracked texel mesh, and $\mathcal{B}$ the barycentric interpolation of the texel positions from the canonical coarse mesh $\bar{\mathbf{V}}^\mathrm{trk}_f$.
$\boldsymbol{\delta}^\mathrm{geo}_f$ denotes the canonical texel offsets capturing the local deformations.

The estimated dense-view normal maps $\mathbf{N}^{c}_{\mathbf{J},f}$ from the generated 4DAnyone videos $\mathbf{J}^{c}_f$ provide important cues for finer-level surface deformations~\cite{khirodkar2026sapiens2}, which can be leveraged to refine the geometry through projecting the normals onto the texel space of the template mesh.

However, as mentioned in \cref{sec:method_generation}, the 4DAnyone views $\mathbf{J}^{c}_f$ may lose fine details due to the half-resolution processing.
To address this issue, we thus prioritize the MiniMax H3 view $\mathbf{N}^{c}_{\mathbf{I},f}$  to exclusively occupy the texels they observe, and only use the 4DAnyone normals $\mathbf{N}^{c}_{\mathbf{J},f}$ to fill in the remaining texels.

Based on the projected normals $\hat{\mathbf{n}}_{f,u}$, we then optimize the texel-level offsets $\boldsymbol{\delta}^\mathrm{geo}_f$ such that the normals of the deformed texel mesh in \cref{eq:track_texel} match the projected normals:
\begin{equation}
\min_{\boldsymbol{\delta}^\mathrm{geo}_f}\ \lambda_\mathrm{n}\mathcal{L}_\mathrm{n} + \lambda_\mathrm{sil}\mathcal{L}_\mathrm{sil} + \lambda_\mathrm{reg}\mathcal{L}_\mathrm{lap},
\label{eq:proj}
\end{equation}
where $\mathcal{L}_\mathrm{n}$ denotes the cosine distance between optimized texel normals and projected normals, $\mathcal{L}_\mathrm{sil}$ is the silhouette loss, and $\mathcal{L}_\mathrm{lap}$ is the Laplacian loss.

\subsection{Dynamic and Animatable Geometry}
\label{sec:method_avatar}
In this section, we learn an animatable avatar that maps the skeletal motion $\boldsymbol{\theta}_f$ to texel-level surface geometry $\mathbf{X}_f$, supervised by the 4D performances $\{\mathbf{V}^\mathrm{trk}_f, \mathbf{X}^\mathrm{trk}_f\}_{f=1}^{T}$ obtained from our consistent performance tracking (\cref{sec:method_tracking}).

\noindent\textbf{Dynamic Template Mesh.} Following the design in the consistent performance tracking (\cref{sec:method_tracking}), a drivable template mesh $\mathbf{V}_f$ is adopted for modeling large, motion-dependent clothing deformations, such as the swinging of loose skirts:
\begin{equation}
\footnotesize
\mathbf{V}_f = f_\mathrm{lbs}\Big(f_\mathrm{eg}\big(\bar{\mathbf{V}}, \mathcal{F}_\mathrm{eg}(\boldsymbol{\theta}_f)\big) + \mathcal{F}_\mathrm{delta}(\boldsymbol{\theta}_f),\ \boldsymbol{\theta}_f\Big),
\label{eq:template}
\end{equation}
where $f_\mathrm{eg}$ denotes the embedded deformation~\cite{sumner2007embedded} of the template.
Following the design of Habermann et al.~\cite{habermann2021real}, two separate graph convolutional networks regress the deformation from the skeletal motion: $\mathcal{F}_\mathrm{eg}$ predicts the rotation and translation of each embedded graph node, and $\mathcal{F}_\mathrm{delta}$ predicts the per-vertex displacements.
Both networks are supervised by the coarse tracked template meshes $\mathbf{V}^\mathrm{trk}_f$:
\begin{equation}
\min_{\mathcal{F}_\mathrm{eg},\,\mathcal{F}_\mathrm{delta}}\ \lambda_\mathrm{v}\big\|\mathbf{V}_f - \mathbf{V}^\mathrm{trk}_f\big\|_2^2 + \lambda_\mathrm{lap}\mathcal{L}_\mathrm{lap}.
\label{eq:template_loss}
\end{equation}

\noindent\textbf{Texel-aligned Dynamic Geometry.} On top of the coarse deformed template mesh $\bar{\mathbf{V}}_f$, we further learn the fine wrinkles and local clothing deformations as per-texel offsets in canonical space:
\begin{equation}
\mathbf{X}_f = f_\mathrm{lbs}\big(\mathcal{B}(\bar{\mathbf{V}}_f) + \boldsymbol{\delta}_f,\ \boldsymbol{\theta}_f\big),
\label{eq:texel}
\end{equation}
where $\mathcal{B}$ is the barycentric interpolation as in \cref{eq:track_texel}, and the offsets $\boldsymbol{\delta}_f = \mathcal{F}_\mathrm{tex}(\mathbf{T}^\mathrm{p}_f)$ are predicted by a U-Net $\mathcal{F}_\mathrm{tex}$ in the texture space, conditioned on the temporal positional map $\mathbf{T}^\mathrm{p}_f$, which stacks the posed template meshes $\mathbf{V}_{f-2:f}$ of the last three frames after factoring out the global rotation and translation of frame $f$.
$\mathcal{F}_\mathrm{tex}$ is supervised by the tracked texel meshes $\mathbf{X}^\mathrm{trk}_f$ with
\begin{equation}
\min_{\mathcal{F}_\mathrm{tex}}\ \lambda_\mathrm{v}\big\|\mathbf{X}_f - \mathbf{X}^\mathrm{trk}_f\big\|_2^2 + \lambda_\mathrm{lap}\mathcal{L}_\mathrm{lap} + \lambda_\mathrm{nc}\mathcal{L}_\mathrm{nc},
\label{eq:texel_loss}
\end{equation}
where $\mathcal{L}_\mathrm{nc}$ denotes the normal-consistency regularizer.

\noindent\textbf{Texel-aligned Dynamic Normal.} High-frequency wrinkles exceed what the per-texel offsets can reliably capture, while being critical to synthesize complex visual effects.
To address this, we further learn per-texel normal offsets on top of the frozen texel mesh $\mathbf{X}_f$:
\begin{equation}
\mathbf{T}^\mathrm{n}_f = \mathbf{n}(\mathbf{X}_f) + \mathbf{R}_f\,\Delta\mathbf{n}_f,
\label{eq:normal}
\end{equation}
where $\mathbf{T}^\mathrm{n}_f$ is the dynamic normal texture, $\mathbf{n}(\cdot)$ the per-texel mesh normals, $\mathbf{R}_f$ the per-texel skinning rotation, and the canonical normal offsets $\Delta\mathbf{n}_f = \mathcal{F}_\mathrm{norm}(\mathbf{T}^\mathrm{p}_f)$ are predicted by a U-Net $\mathcal{F}_\mathrm{norm}$ with the same architecture and input as $\mathcal{F}_\mathrm{tex}$.
$\mathcal{F}_\mathrm{norm}$ is supervised with the normal maps $\mathbf{N}^\mathrm{trk}_f$ rendered from the tracked texel meshes $\mathbf{X}^\mathrm{trk}_f$ by minimizing
$
\lambda_\mathrm{n}\mathcal{L}_\mathrm{n} + \lambda_\mathrm{ssim}\mathcal{L}_\mathrm{ssim} + \lambda_\mathrm{perc}\mathcal{L}_\mathrm{perc},
\label{eq:normal_loss}
$
where each term compares the normal map $\mathbf{N}_f$ rendered with $\mathbf{T}^\mathrm{n}_f$ against $\mathbf{N}^\mathrm{trk}_f$.

\subsection{Neural Deferred Rendering}
\label{sec:method_renderer}
Given an animatable geometry, previous works typically learn the dynamic appearance as dynamic textures~\cite{habermann2021real,bagautdinov2021driving} or 3D Gaussian splats~\cite{Pang_2024_CVPR,li2024animatablegaussians,zhu2026ultra,steiner2026autoregressive} by fitting multi-view imagery.
However, learning these representations relies on well-calibrated multi-view images; otherwise, the conflicting supervision across views leads to ghosting artifacts or blurry appearance.
Generated videos inherently cannot meet this requirement, as they are view-inconsistent and never perfectly pixel-aligned with the tracked geometry.

In contrast, the normal and albedo maps estimated from each generated frame are inherently pixel-aligned, providing exactly the alignment required for learning detailed appearance.
We thus learn a neural deferred renderer $\mathcal{D}$~\cite{thies2019deferred}, an image-space U-Net that, at test time, translates a screen-space G-buffer of the target view into shaded RGB colors:
\begin{equation}
\tilde{\mathbf{I}} = \mathcal{D}\big(\mathcal{R}(\mathbf{X}_f, \mathbf{T}^\mathrm{n}_f), \mathcal{R}(\mathbf{X}_f, \mathbf{T}^\mathrm{a}), \mathbf{M}\big),
\label{eq:renderer_inference}
\end{equation}
where the per-pixel normals and albedo are rasterized by $\mathcal{R}$ from the posed texel mesh $\mathbf{X}_f$ (\cref{eq:texel}) with the dynamic normal texture $\mathbf{T}^\mathrm{n}_f$ predicted by our dynamic avatar and a static albedo atlas $\mathbf{T}^\mathrm{a}$ baked from multi-view renderings of the template, respectively, and $\mathbf{M}$ denotes the foreground mask.

\section{Experiments}
\label{sec:experiments}

In this section, we demonstrate one-shot creation of dynamic animatable avatars for diverse subject identities, human performances, and viewpoints, as shown in \cref{fig:hero_qual}.
We first describe the experiment setup, followed by the comparison with state-of-the-art baselines in \cref{sec:exp_comparisons} and ablation study in \cref{sec:exp_ablation}.

\begin{figure}[t]
\centering
\includegraphics[width=\linewidth]{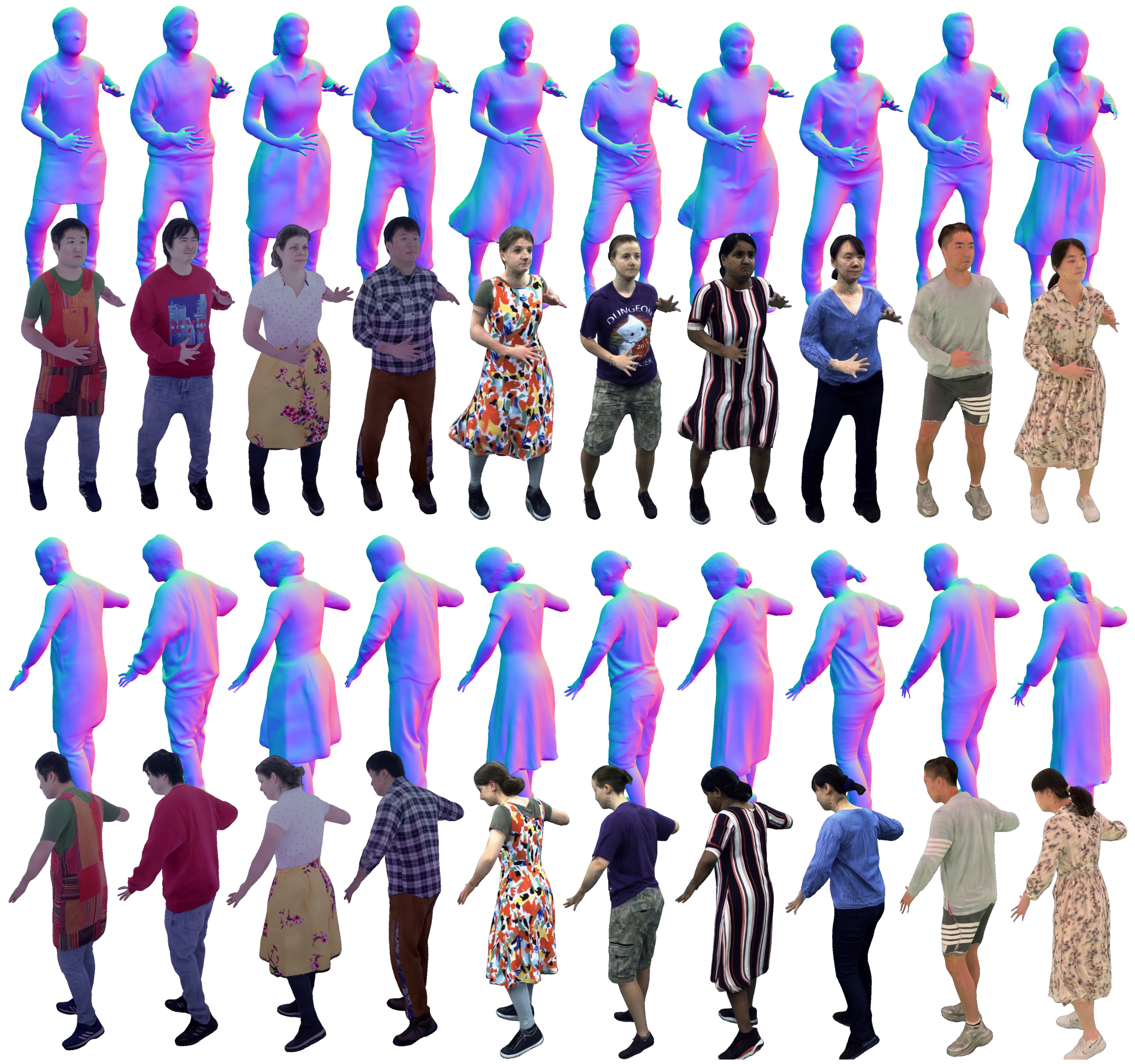}
\caption{
\textbf{Qualitative Results.}
\methodname{} learns dynamic and animatable 3D avatars from static textured templates, covering diverse identities and challenging outfits such as loose dresses.
}
\label{fig:hero_qual}
\vspace{-1em}
\end{figure}

\paragraph{Datasets \& Metrics.}
We evaluate on calibrated multi-view studio datasets~\cite{zhu2026ultra,habermann2021real} covering diverse outfits, human performances, viewpoints, and capture environments, under test motions independent of the driving motions used to synthesize our training videos.
We reconstruct a skinned template from rest-pose images, animate it with ground-truth SMPL-X poses, and compare its renderings against frontal and back camera views.
We report PSNR, SSIM~\cite{wang2004image}, and LPIPS~\cite{zhang2018perceptual} on a cropped foreground-centered region to measure pixel-level, structural, and perceptual reconstruction quality, avoiding background bias.
Crucially, we also evaluate Fréchet Video Distance (FVD)~\cite{unterthiner2018towards} to assess the temporal coherence, realism, and motion consistency of our rendered video sequences.

\paragraph{Baselines.}
We compare our method with three major single-shot avatar creation paradigms: 1) feed-forward models LHM++~\cite{qiu2025lhm++} and DynaAvatar~\cite{kwon2026dynaavatar} reconstruct an animatable avatar from five rest-pose views and a single image, respectively; 2) PERSONA~\cite{sim2025persona} learns a personalized avatar from pose-rich monocular videos generated from the frontal rest-pose view image; 3) ExAvatar~\cite{moon2024expressive} fits the same generated five-view videos as our pipeline, using ground-truth SMPL-X poses and camera parameters.

\subsection{Comparisons with Studio-Captured Subjects}
\label{sec:exp_comparisons}

\begin{table}[t]
\centering
\footnotesize
\setlength{\tabcolsep}{4pt}
\caption{
\textbf{Quantitative evaluation of novel pose synthesis.}
Scores are averaged equally across four subjects.
Best results are shown in \textbf{bold} and second-best results are \underline{underlined}.
}
\label{tab:comparison}
\begin{tabular*}{\linewidth}{@{\extracolsep{\fill}}lcccc@{}}
\toprule
Method & PSNR$\uparrow$ & SSIM$\uparrow$ & LPIPS$\downarrow$ & FVD$\downarrow$ \\
\midrule
LHM++~\cite{qiu2025lhm++} & 24.19 & 0.9399 & \underline{0.0626} & 81.2 \\
DynaAvatar~\cite{kwon2026dynaavatar} & 25.55 & 0.9421 & 0.0733 & 118.0 \\
PERSONA~\cite{sim2025persona} & 24.90 & 0.9410 & 0.0809 & 109.2 \\
ExAvatar~\cite{moon2024expressive} & \underline{26.50} & \textbf{0.9437} & 0.0705 & \underline{71.5} \\
\midrule
Ours & \textbf{26.55} & \underline{0.9436} & \textbf{0.0502} & \textbf{18.1} \\
\bottomrule
\end{tabular*}
\end{table}

\begin{figure*}[t]
\centering
\includegraphics[width=\linewidth]{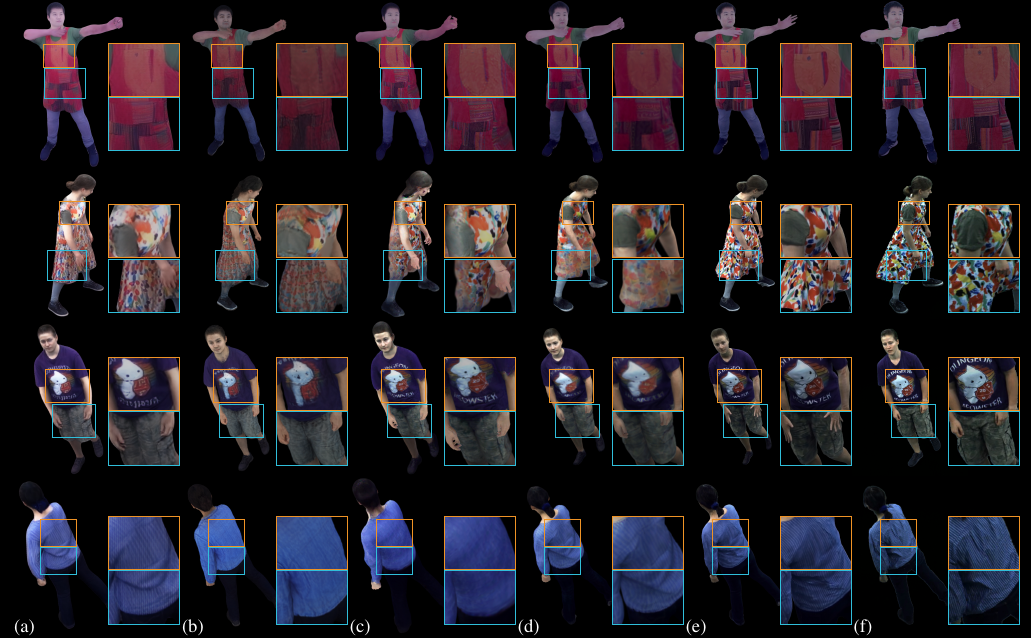}
\caption{
\textbf{Qualitative Comparison.} We compare the avatars created by (a)~LHM++~\cite{qiu2025lhm++}, (b)~DynaAvatar~\cite{kwon2026dynaavatar}, (c)~PERSONA~\cite{sim2025persona}, (d)~ExAvatar~\cite{moon2024expressive}, and (e)~\textbf{Ours} driven by novel poses unseen during training against (f)~the ground truth. %
}
\vspace{-1em}
\label{fig:comparison_qual}
\end{figure*}

We compare our method against the baselines on novel view rendering under the test motions.
As shown in \cref{tab:comparison}, our method achieves the highest PSNR and outperforms all baselines by a large margin on the perceptual metrics LPIPS and FVD.
Although SSIM tends to favor over-smoothed results, \cref{fig:comparison_qual} further illustrates our superior visual quality.
Compared with the baselines, which either miss clothing details (DynaAvatar and PERSONA) or keep the garments close to the skinned body (LHM++ and ExAvatar), our method preserves sharp high-frequency textures and reproduces motion-dependent wrinkles with natural garment deformations closest to the ground truth.

\subsection{Ablation Study}
\label{sec:exp_ablation}

\subsubsection{Performance Generation and Tracking}
\label{subsubsec:exp_4drecon}

\begin{figure}[!htb]
\centering
\includegraphics[width=\linewidth]{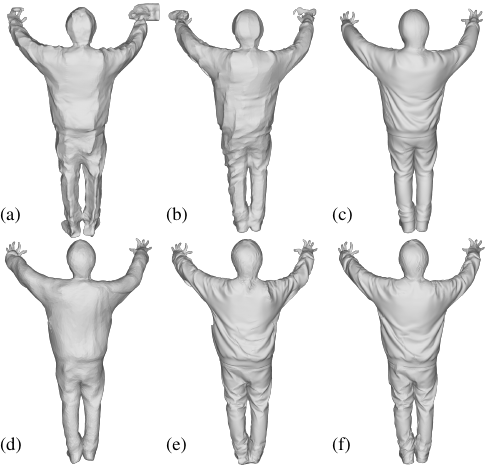}
\caption{
\textbf{Qualitative Ablation on Performance Generation and Tracking.}
(a)~\mbox{MiniMax + ProbeSDF}, (b)~\mbox{4DAnyone + ProbeSDF}, (c)~\mbox{4DAnyone + Ours}, (d)~\mbox{w/o Fine}, (e)~\mbox{w/o Coarse}, and (f)~\textbf{Ours}. Notice that \mbox{4DAnyone + Ours} applies only our tracking pipeline on vanilla 4DAnyone without dynamic injection.
}
\label{fig:ablation_qual}
\end{figure}

\noindent\textbf{Reconstruction Baseline.} We first consider reconstruction baselines without our consistent performance tracking.
We adopt ProbeSDF~\cite{toussaint2025probesdf} to reconstruct the geometry directly from the videos generated by MiniMax H3 and 4DAnyone, termed \textbf{MiniMax+ProbeSDF}~(a) and \textbf{4DAnyone+ProbeSDF}~(b), respectively.
Specifically, the 4DAnyone videos follow the vanilla setting of 4DAnyone (\cref{eq:4danyone}), \ie, only the frontal MiniMax H3 video is taken as input.
As shown in \cref{fig:ablation_qual}(a) and (b), neither baseline reconstructs visually plausible geometry due to the inconsistency of the generated multi-view videos.
In contrast, applying our consistent performance tracking to the same vanilla 4DAnyone videos, termed \textbf{4DAnyone+Ours}~(c), recovers the clothing deformations and produces clean geometry represented by a template mesh with consistent correspondences over time.

\noindent\textbf{Dynamic Injection.} Although \textbf{4DAnyone+Ours} yields clean geometry, the detailed clothing wrinkles on the back are largely missing, as the back views hallucinated by vanilla 4DAnyone typically lack such details.
Our full pipeline, termed \textbf{Ours}~(f), further adopts dynamic injection (\cref{eq:injection}) to propagate the expressive clothing dynamics of the MiniMax H3 videos to the dense-view videos, which allows our tracking pipeline to faithfully recover fine-grained wrinkles on the back.

\noindent\textbf{Coarse Alignment.} The mesh obtained by our coarse alignment alone, termed \textbf{w/o Fine}~(d), already captures the overall body and clothing shape, and thus provides a smooth and reliable initialization for the subsequent detail registration.
Without the coarse alignment, \ie, directly registering the fine-grained details onto the skinned template, termed \textbf{w/o Coarse}~(e), the tracked geometry suffers from noticeable artifacts.

\subsubsection{Dynamic Avatar Modeling}
\label{subsubsec:exp_dyna}

\begin{table}[t]
\centering
\footnotesize
\setlength{\tabcolsep}{3pt}
\caption{
\textbf{Ablation on avatar representation.} We ablate the geometry representation and appearance modeling of our avatar, evaluated under novel poses unseen during training.
}
\label{tab:ablation}
\begin{tabular}{lcccc}
\toprule
Method & PSNR$\uparrow$ & SSIM$\uparrow$ & LPIPS$\downarrow$ & FVD$\downarrow$ \\
\midrule
4DAnyone~\cite{jin20264danyone}      + w/o Tracking & 26.45 & 0.915 & 0.147 & 40.5 \\
MiniMax H3~\cite{minimax2026h3} + w/o Tracking & 27.58 & \underline{0.918} & 0.135 & 20.8 \\
4DAnyone~\cite{jin20264danyone}      + Tracking & 27.06 & \underline{0.918} & 0.117 & 36.9 \\
MiniMax H3~\cite{minimax2026h3} + Tracking & \underline{28.16} & \underline{0.918} & \underline{0.109} & \underline{15.7} \\
\midrule
\textbf{Ours} & \textbf{28.35} & \textbf{0.922} & \textbf{0.084} & \textbf{14.0} \\
\bottomrule
\end{tabular}
\end{table}

\begin{figure}[!htb]
\centering
\includegraphics[width=\linewidth]{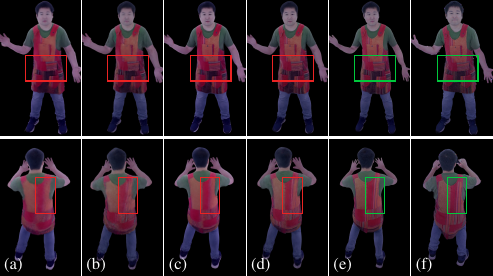}
\caption{
\textbf{Qualitative Ablation on Avatar Representation.}
(a)~\mbox{4DAnyone + w/o Tracking}, (b)~\mbox{MiniMax H3 + w/o Tracking}, (c)~\mbox{4DAnyone + Tracking}, (d)~\mbox{MiniMax H3 + Tracking}, (e)~\textbf{Ours}, and (f)~the ground truth, under novel poses unseen during training.
}
\label{fig:avatar_ablation_qual}
\end{figure}

We examine how to supervise geometry and how to apply supervision from the generated videos.

\noindent\textbf{Geometry Supervision.} We consider two alternatives for the geometry: 1) learning Gaussian splats on top of the skinned texel template mesh $f_\mathrm{lbs}(\mathcal{B}(\bar{\mathbf{V}}), \boldsymbol{\theta}_f)$ solely from the video supervision, termed \textbf{w/o Tracking}; and 2) learning them on the texel mesh $\mathbf{X}_f$ (\cref{eq:texel}) supervised by our tracked 4D performances, termed \textbf{Tracking}, which is the geometry adopted in our method.

\noindent\textbf{Video Supervision.} We consider three alternatives for applying the supervision from the generated videos: 1) training the Gaussians directly on the dense-view 4DAnyone videos, termed \textbf{4DAnyone}; 2) training them on the MiniMax H3 videos, whose frames are warped onto the renderings of the static-textured tracked texel meshes $\mathbf{X}^\mathrm{trk}_f$ with RAFT~\cite{teed2020raft} optical flow, termed \textbf{MiniMax H3}; and 3) learning the dynamic appearance with our neural deferred renderer (\cref{sec:method_renderer}) trained on the MiniMax H3 videos and Sapiens2~\cite{khirodkar2026sapiens2} normals, termed \textbf{Ours}.

\Cref{tab:ablation} and \cref{fig:avatar_ablation_qual} show the quantitative and qualitative results of all variants driven by novel motions unseen during training.
First, without the supervision from our consistent performance tracking, \ie, \textbf{w/o Tracking}~(a,b), the learned avatars exhibit noticeable errors around the arms and body, regardless of which videos they are trained on.
Second, even with the tracked geometry as supervision, the avatars trained on the \textbf{4DAnyone} videos miss appearance details on the back, \eg, the stripe patterns on the back of the garment are blurred in (c) compared with (e).
Finally, by training the neural deferred renderer on geometry-aligned data, \ie, the generated frames paired with their pixel-aligned normal estimates, \textbf{Ours}~(e) achieves the finest details and faithfully preserves both texture patterns and clothing wrinkles.

\section{Conclusion}
\label{sec:conclusion}

We presented a framework that creates a dynamic and animatable avatar from a static textured asset, whose core is a two-stage video generation pipeline synthesizing identity-preserving and well-synchronized multi-view performance videos under diverse driving motions.
Through template-based non-rigid registration, these generated videos are turned into spatially and temporally consistent 4D performances, which are further learned as a dynamic and animatable avatar.
The resulting avatar is rendered into photorealistic images by a neural deferred renderer, which faithfully models challenging loose garments such as dresses under novel views and novel motions, going significantly beyond the skinned template and baseline approaches.

{
    \small
    \bibliographystyle{ieeenat_fullname}
    \bibliography{main}
}

\clearpage
\raggedbottom
\maketitlesupplementary
\appendix
In this supplementary material, we provide additional details on the driving motion library (\cref{sec:supp_motion}), the multi-view performance generation (\cref{sec:supp_generation}), the consistent performance tracking (\cref{sec:supp_tracking}), the dynamic avatar (\cref{sec:supp_avatar}), and the neural deferred renderer (\cref{sec:supp_renderer}), followed by additional results (\cref{sec:supp_results}) and a discussion of limitations (\cref{sec:supp_limitations}).

\section{Driving Motion Library}
\label{sec:supp_motion}

Our shared training motion library $\mathcal{S}$ contains 80 SMPL-X motion sequences used for all subjects.
Among all training sequences, 46 are generated from text prompts with Kimodo~\cite{rempe2026kimodo} (\cref{tab:supp_prompts}), covering a wide range of motions, including isolated body-part motions, whole-body exercises, sports, and dance.
The remaining 34 are clips selected from the training split of one studio performance capture~\cite{zhu2026ultra}, where we extract 120-frame candidate clips and perform farthest point sampling in the latent space of a pretrained motion encoder~\cite{petrovich2023tmr} to maximize motion diversity.
Each sequence consists of 110 motion frames, preceded by the template rest pose and a 10-frame linear transition into the first pose.

The test motions are taken from the testing split of the same studio performance capture~\cite{zhu2026ultra,habermann2021real}, where the high-quality ground-truth footage is available for evaluation.

\begin{table*}[t]
\centering
\footnotesize
\setlength{\tabcolsep}{3pt}
\caption{\textbf{Our text prompts for generating the driving motions with Kimodo~\cite{rempe2026kimodo}.} Each prompt is abbreviated to a short summary for brevity.}
\label{tab:supp_prompts}
\begin{tabular}{rl|rl|rl}
\toprule
ID & Prompt & ID & Prompt & ID & Prompt \\
\midrule
M01 & Head turns & M17 & Repeated shallow hip-hinge bows & M33 & Continuous gentle chest-level claps \\
M02 & Head nods & M18 & Side-to-side weight transfer & M34 & Repeated tiny two-footed hops \\
M03 & Head tilts & M19 & Small hip circles & M35 & Compact dance groove \\
M04 & Repeated shoulder shrugs & M20 & Repeated shallow squat and rise & M36 & Low opposite-elbow march \\
M05 & Shoulder rolls & M21 & Heel raises & M37 & Basketball crossover with weight shifts \\
M06 & Bent-arm lateral raises & M22 & Toe lifts & M38 & Basketball set-shot rehearsal \\
M07 & Alternating forward arm raises & M23 & Low marching & M39 & Badminton overhead clear and recovery \\
M08 & Elbow curls & M24 & Standing hamstring curls & M40 & Boxing jab-cross with a small slip \\
M09 & Tucked-elbow arm rotations & M25 & Lateral toe taps & M41 & Alternating inside-foot soccer passes \\
M10 & Palm turns & M26 & Forward-backward toe taps & M42 & Grounded speed-skater side steps \\
M11 & Compact wrist-led wave & M27 & Repeated low knee opening & M43 & Solo salsa-style forward-back basic \\
M12 & Short push and retract & M28 & Repeated short split-stance dips & M44 & Standing twist with counter-rotating arms \\
M13 & Continuous compact arm swings & M29 & Repeated shallow lateral lunges & M45 & Compact running-man dance \\
M14 & Round and straighten upper back & M30 & Repeated small-area pivots & M46 & Standing body wave with knee and arm coupling \\
M15 & Planted torso twist & M31 & Repeated single-arm overhead reaches &  &  \\
M16 & Standing side bends & M32 & Low cross-body sweep &  &  \\
\bottomrule
\end{tabular}
\end{table*}

\section{Multi-view Performance Generation}
\label{sec:supp_generation}

\paragraph{Camera setup.}
Following the default setting of 4DAnyone~\cite{jin20264danyone}, all generated videos (\ie, the injected MiniMax H3 references and the 4DAnyone dense-view videos) share a virtual ring of $24$ cameras $\mathcal{C}_d$ around the subject.
The cameras are placed at azimuths spaced by $15^\circ$ and an elevation of $15^\circ$, looking at a point 1\,m above the ground.
They share a focal length of 1664 pixels and a resolution of $720\times1280$, and only the camera distance is solved per sequence to frame the full body.
Specifically, MiniMax H3~\cite{minimax2026h3} generates the reference videos of the frontal view $c_0$ at azimuth $0^\circ$ and the four other viewpoints $\mathcal{C}_r$ of 4DAnyone at azimuths $60^\circ$, $135^\circ$, $210^\circ$, and $285^\circ$.

\paragraph{MiniMax H3 conditioning.}
For each reference view $c \in \{c_0\} \cup \mathcal{C}_r$, we run MiniMax H3~\cite{minimax2026h3} in its reference-to-video mode with three input conditions (\cref{fig:supp_minimax}):
1) the renderings of the rest-pose template from all five reference views, which define the subject's identity, with the corresponding view $c$ as the first condition image;
2) the clay-shaded SMPL-X body rendered from view $c$, which provides the driving motion and camera view signals without identity information; and
3) a text prompt that describes the subject's clothing, the motion, and the camera viewpoint.

\begin{figure}[tb]
\centering
\includegraphics[width=\linewidth]{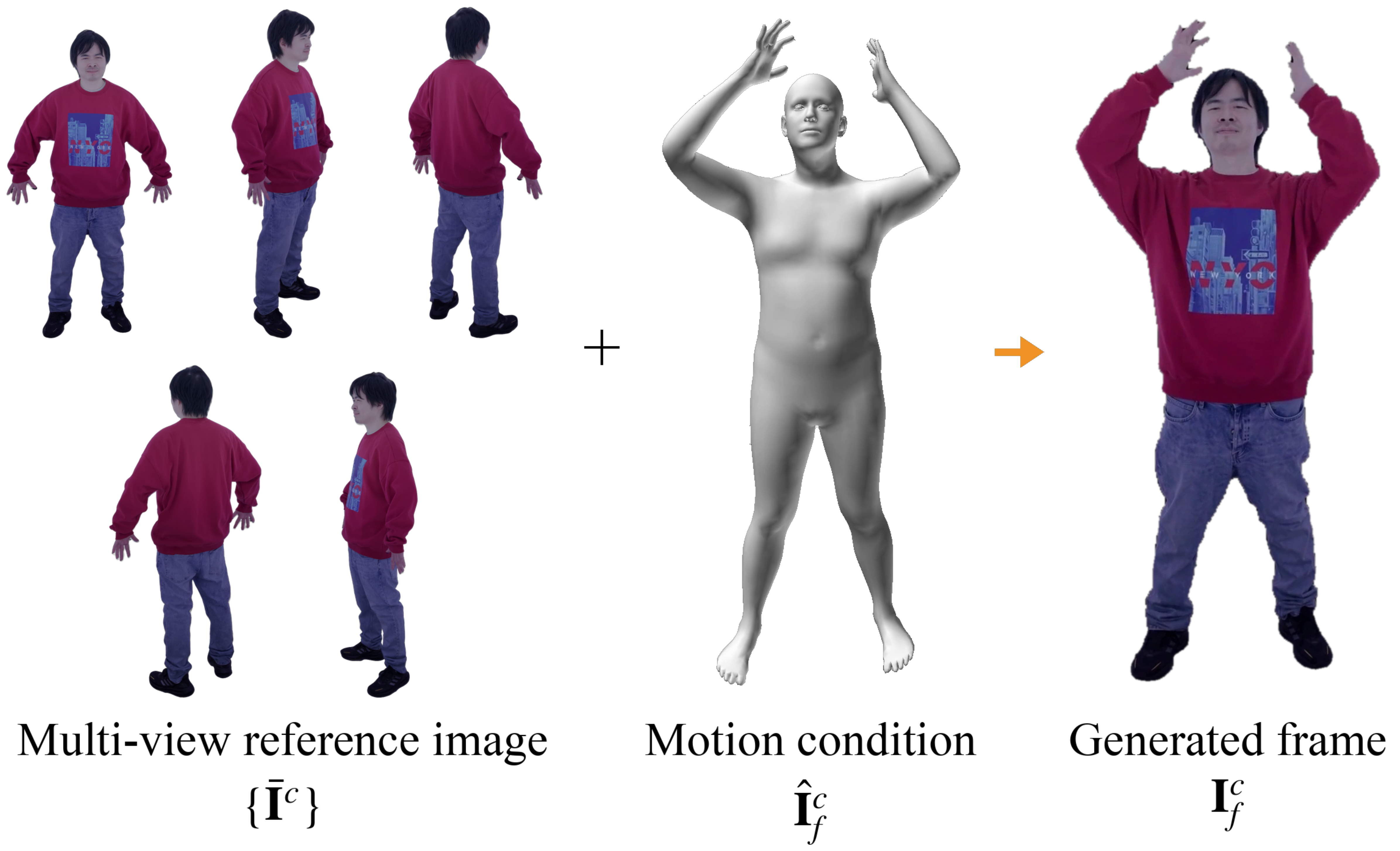}
\caption{
\textbf{MiniMax H3 conditioning.} MiniMax H3 takes the multi-view rest-pose renderings of the template as reference images, with the target view placed first.
The clay-shaded SMPL-X body rendered from the target view serves as the reference video.
Given these conditions, MiniMax H3 generates the subject performing the driving motion from the same viewpoint.
}
\label{fig:supp_minimax}
\end{figure}

\paragraph{Dynamic injection.}
\cref{fig:supp_injection} illustrates our dynamic injection.
We first run MiniMax H3 independently for each reference view $c \in \{c_0\} \cup \mathcal{C}_r$ (\cref{fig:supp_injection}a), which generates five monocular videos with expressive clothing dynamics but without any cross-view constraint.
Since their clay conditions are rendered from the same SMPL-X motion through the calibrated cameras of 4DAnyone, each generated video is registered to a known camera in the world frame (\cref{fig:supp_injection}b).
We then feed the frontal video into 4DAnyone as its input view and replace the four reference views with the remaining MiniMax H3 videos, while the driving SMPL-X motion is provided directly instead of being estimated from the input video.
Finally, 4DAnyone generates the 24 dense views $\mathcal{C}_d$ (\cref{fig:supp_injection}c), which inherit the clothing dynamics of the injected videos while improving the cross-view consistency.

\begin{figure}[t]
\centering
\includegraphics[width=\linewidth]{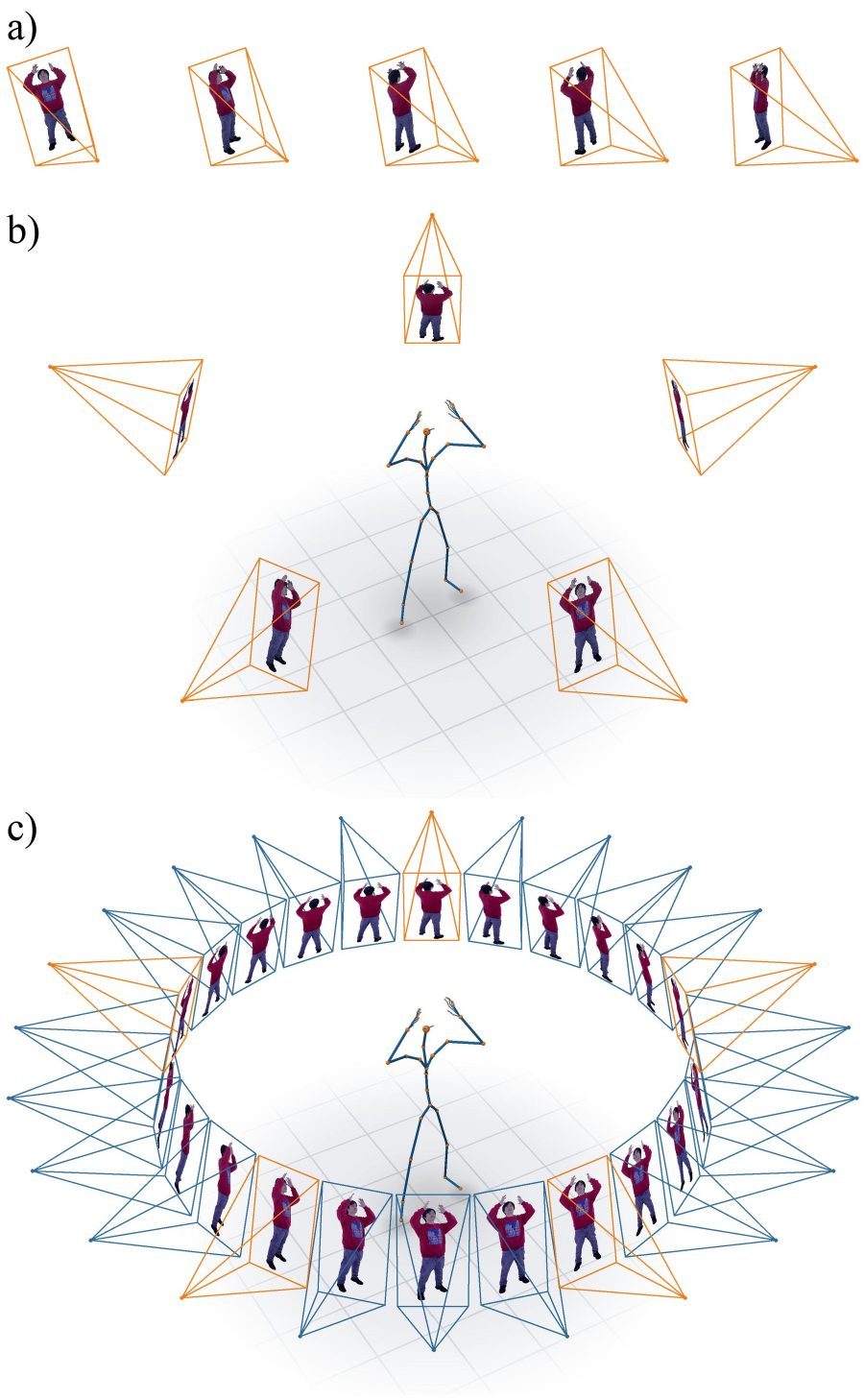}
\caption{\textbf{Multi-view Performance Generation.} a) MiniMax H3 is run independently for each of the five sparse views as a motion-driven image animation model (orange). b) The five generated videos are placed in the calibrated cameras defined by 4DAnyone around the shared driving pose, serving as its frontal input view and four reference views. c) The 24 dense views generated by 4DAnyone (blue) from the five injected MiniMax H3 views (orange).}
\label{fig:supp_injection}
\end{figure}

\section{Consistent Performance Tracking}
\label{sec:supp_tracking}

\paragraph{Coarse alignment.}
To align the skinned template mesh $\bar{\mathbf{V}}$ with the generated multi-view videos, we optimize a canonical per-vertex deformation $\mathbf{D}_f$ by minimizing
\begin{equation}
\min_{\mathbf{D}_f}\ \lambda_\mathrm{cham}\mathcal{L}_\mathrm{cham} + \lambda_\mathrm{corr}\mathcal{L}_\mathrm{corr} + \lambda_\mathrm{lap}\mathcal{L}_\mathrm{lap},
\label{eq:supp_coarse}
\end{equation}
where $\mathcal{L}_\mathrm{cham}$ denotes the chamfer distance to the multi-view reconstruction~\cite{toussaint2025probesdf}, $\mathcal{L}_\mathrm{corr}$ the correspondence-based supervision~\cite{zhu2026ultra}, and $\mathcal{L}_\mathrm{lap}$ the Laplacian mesh regularization.
We set $\lambda_\mathrm{cham}$, $\lambda_\mathrm{corr}$, and $\lambda_\mathrm{lap}$ to 0.01, 1.0, and 0.1, respectively.

\paragraph{Fine-grained detail registration.}
To capture the fine wrinkles on top of the coarse tracked mesh, we optimize the canonical per-texel offsets $\boldsymbol{\delta}^\mathrm{geo}_f$ by minimizing
\begin{equation}
\min_{\boldsymbol{\delta}^\mathrm{geo}_f}\ \lambda_\mathrm{n}\mathcal{L}_\mathrm{n} + \lambda_\mathrm{sil}\mathcal{L}_\mathrm{sil} + \lambda_\mathrm{reg}\mathcal{L}_\mathrm{lap},
\label{eq:supp_fine}
\end{equation}
where $\mathcal{L}_\mathrm{n}$ denotes the cosine distance between the texel normals and the projected normals, $\mathcal{L}_\mathrm{sil}$ the silhouette loss, and $\mathcal{L}_\mathrm{lap}$ the Laplacian mesh regularization.
We set $\lambda_\mathrm{n}$, $\lambda_\mathrm{sil}$, and $\lambda_\mathrm{reg}$ to 1.0, 1.0, and 0.1, respectively.

\section{Dynamic Animatable Geometry}
\label{sec:supp_avatar}

\paragraph{Dynamic template mesh.}
To model large, motion-dependent clothing deformations, we train the graph convolutional networks $\mathcal{F}_\mathrm{eg}$ and $\mathcal{F}_\mathrm{delta}$~\cite{habermann2021real} by minimizing
\begin{equation}
\min_{\mathcal{F}_\mathrm{eg},\,\mathcal{F}_\mathrm{delta}}\ \lambda_\mathrm{v}\big\|\mathbf{V}_f - \mathbf{V}^\mathrm{trk}_f\big\|_2^2 + \lambda_\mathrm{lap}\mathcal{L}_\mathrm{lap},
\label{eq:supp_template}
\end{equation}
where the first term measures the per-vertex distance to the coarse tracked template mesh $\mathbf{V}^\mathrm{trk}_f$, and $\mathcal{L}_\mathrm{lap}$ denotes the Laplacian mesh regularization.
We set $\lambda_\mathrm{v}$ and $\lambda_\mathrm{lap}$ to 1.0 and 0.1, respectively.

\paragraph{Texel-aligned dynamic geometry.}
To learn the fine wrinkles and local clothing deformations as per-texel offsets, we train the U-Net $\mathcal{F}_\mathrm{tex}$ by minimizing
\begin{equation}
\min_{\mathcal{F}_\mathrm{tex}}\ \lambda_\mathrm{v}\big\|\mathbf{X}_f - \mathbf{X}^\mathrm{trk}_f\big\|_2^2 + \lambda_\mathrm{lap}\mathcal{L}_\mathrm{lap} + \lambda_\mathrm{nc}\mathcal{L}_\mathrm{nc},
\label{eq:supp_texel}
\end{equation}
where the first term measures the per-texel distance to the tracked texel mesh $\mathbf{X}^\mathrm{trk}_f$, $\mathcal{L}_\mathrm{lap}$ denotes the Laplacian mesh regularization, and $\mathcal{L}_\mathrm{nc}$ the normal-consistency regularizer.
We set $\lambda_\mathrm{v}$, $\lambda_\mathrm{lap}$, and $\lambda_\mathrm{nc}$ to 1.0, 0.05, and 100, respectively.

\paragraph{Texel-aligned dynamic normal.}
To capture the high-frequency wrinkles beyond the per-texel offsets, we train the U-Net $\mathcal{F}_\mathrm{norm}$ by minimizing
\begin{equation}
\min_{\mathcal{F}_\mathrm{norm}}\ \lambda_\mathrm{n}\mathcal{L}_\mathrm{n} + \lambda_\mathrm{ssim}\mathcal{L}_\mathrm{ssim} + \lambda_\mathrm{perc}\mathcal{L}_\mathrm{perc},
\label{eq:supp_normal}
\end{equation}
where each term compares the normal map rendered with the dynamic normal texture $\mathbf{T}^\mathrm{n}_f$ against the normal map $\mathbf{N}^\mathrm{trk}_f$ rendered from the tracked texel mesh.
We set $\lambda_\mathrm{n}$, $\lambda_\mathrm{ssim}$, and $\lambda_\mathrm{perc}$ to 1.0, 0.4, and 0.017, respectively.

\section{Neural Deferred Renderer}
\label{sec:supp_renderer}

\paragraph{Network architecture.}
The renderer $\mathcal{D}$ leverages a four-level U-Net~\cite{ronneberger2015u} architecture without normalization layers, which takes the concatenated per-pixel normal map, albedo map, and foreground mask as input and predicts the RGB image.
Each encoder level applies two $3\times3$ convolutions with LeakyReLU activations at 64, 128, 256, and 512 feature channels, followed by max pooling.
Each decoder level bilinearly upsamples the features, concatenates them with the encoder features of the same resolution via a skip connection, and applies two convolutions, before a final $1\times1$ convolution outputs the RGB colors.
For adversarial training, we adopt a two-scale conditional PatchGAN discriminator~\cite{isola2017image,wang2018high} with spectral normalization.
It takes the input normal, albedo, and mask maps concatenated with either the real or the generated image, and classifies overlapping patches as real or fake at full and half resolution.
Both networks are trained on $512\times512$ image patches.

\paragraph{Training.}
For each frame $\mathbf{I}$ of the MiniMax H3 generated videos, the input normal and albedo maps are estimated by Sapiens2~\cite{khirodkar2026sapiens2} $\mathcal{P}_\mathrm{sapiens}$ and an intrinsic decomposition model~\cite{corbi2026albedo} $\mathcal{P}_\mathrm{albedoLBM}$, respectively, while the generated frame serves as the target.
The deferred renderer $\mathcal{D}$ is supervised with a weighted sum of L2, SSIM~\cite{wang2004image}, and perceptual~\cite{johnson2016perceptual} losses, together with a conditional least-squares adversarial loss~\cite{mao2017least} from the PatchGAN discriminator~\cite{isola2017image} and a discriminator feature-matching loss~\cite{wang2018high}:
\begin{equation}
\begin{aligned}
\tilde{\mathbf{I}} &= \mathcal{D}\big(\mathcal{P}_\mathrm{sapiens}(\mathbf{I}), \mathcal{P}_\mathrm{albedoLBM}(\mathbf{I}), \mathbf{M}\big), \\
\mathcal{L} &= \lambda_\mathrm{L2}\, \mathcal{L}_\mathrm{L2}(\tilde{\mathbf{I}}, \mathbf{I}) + \lambda_\mathrm{ssim}\, \mathcal{L}_\mathrm{ssim}(\tilde{\mathbf{I}}, \mathbf{I}) \\
&\quad + \lambda_\mathrm{perc}\, \mathcal{L}_\mathrm{perc}(\tilde{\mathbf{I}}, \mathbf{I}) + \lambda_\mathrm{adv}\, \mathcal{L}_\mathrm{adv}(\tilde{\mathbf{I}}, \mathbf{I}) + \lambda_\mathrm{fm}\, \mathcal{L}_\mathrm{fm}(\tilde{\mathbf{I}}, \mathbf{I}),
\end{aligned}
\label{eq:renderer_training}
\end{equation}
where $\tilde{\mathbf{I}}$ denotes the rendered image.
We set $\lambda_\mathrm{L2}$, $\lambda_\mathrm{ssim}$, $\lambda_\mathrm{perc}$, $\lambda_\mathrm{adv}$, and $\lambda_\mathrm{fm}$ to $1$, $0.2$, $0.01$, $0.01$, and $0.1$, respectively.
Both networks are optimized with Adam~\cite{kingma2014adam} for 20k iterations with a batch size of 16, using learning rates of $4\times10^{-4}$ and $10^{-4}$ for the renderer and the discriminator, respectively.

\paragraph{Albedo atlas and inference.}
The static albedo atlas $\mathbf{T}^\mathrm{a}$ is baked once per subject from renderings of the rest-pose template from 104 viewpoints.
For each view, we estimate the albedo with $\mathcal{P}_\mathrm{albedoLBM}$ and keep only reliable pixels, discarding silhouette and depth edges as well as grazing views.
Then, we optimize a $1024\times1024$ UV atlas to match the weighted per-view estimates.
At test time, we rasterize the static albedo atlas $\mathbf{T}^\mathrm{a}$ together with the predicted dynamic normal texture $\mathbf{T}^\mathrm{n}_f$ from the posed avatar mesh, which replace the image-based estimates in \cref{eq:renderer_training} as the input maps of $\mathcal{D}$.

\section{Additional Results}
\label{sec:supp_results}

\paragraph{Consistent Performance Tracking.}
In \cref{fig:supp_tracking}, we show additional results of our consistent performance tracking.
Our dedicated consistent performance tracking pipeline faithfully recovers the fine clothing wrinkles from the synthesized videos.

\begin{figure*}[t]
\centering
\includegraphics[width=1.0\linewidth]{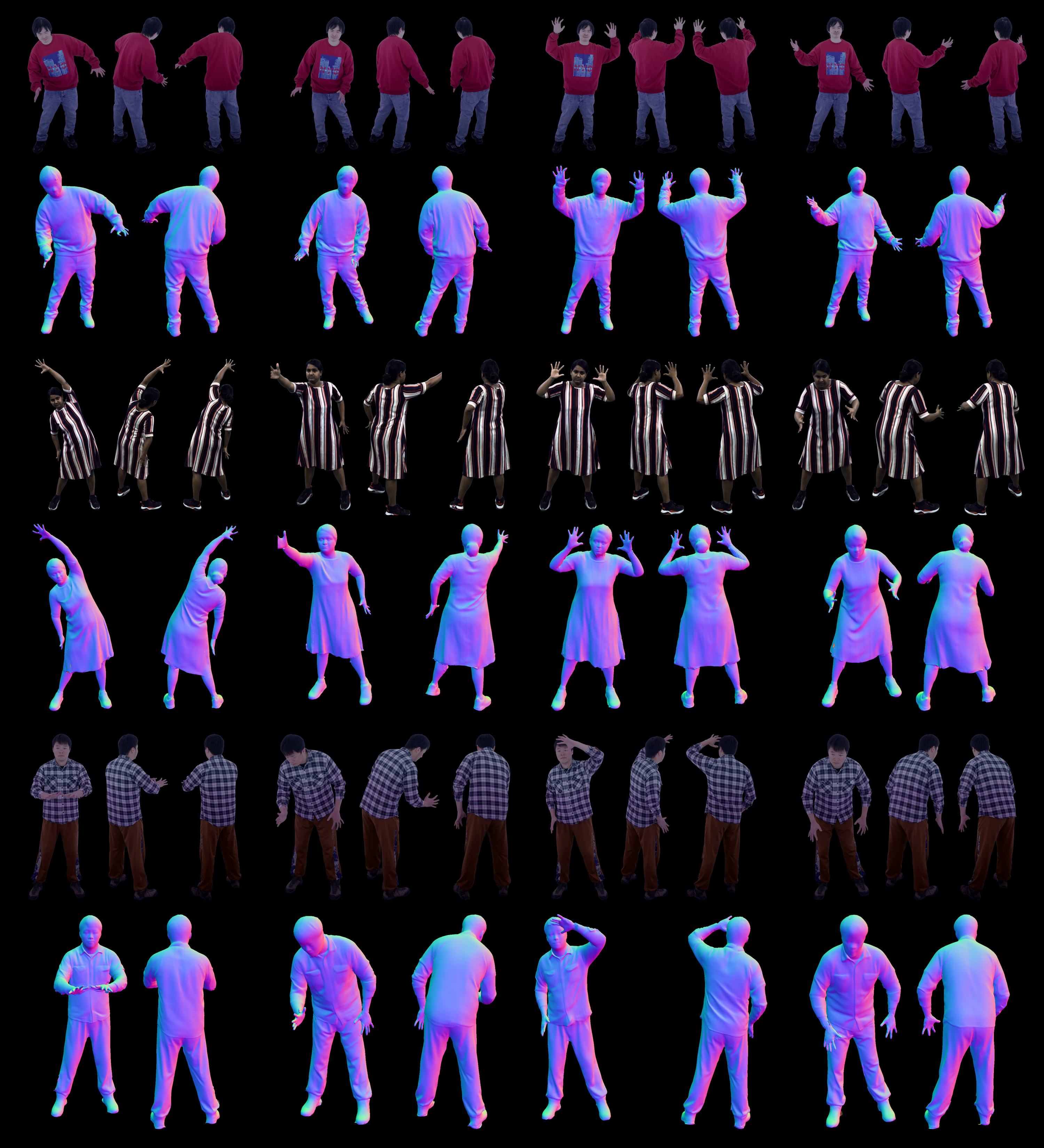}
\caption{
\textbf{Consistent Performance Tracking.} For each frame, the top row shows three of the MiniMax H3 videos injected into 4DAnyone, \ie, the frontal view and the two back-side reference views, and the bottom row shows our tracked geometry of the same frame rendered from the front and the back.
Please \textbf{Zoom-in} to better observe the details.
}
\label{fig:supp_tracking}
\end{figure*}

\paragraph{Qualitative Results on Training Sequences.}
In \cref{fig:supp_train_qual}, we show qualitative results of our avatars on the training sequences, \ie, driven by the motions of our training motion library $\mathcal{S}$.
Our animatable avatar faithfully preserves the detailed, motion-dependent dynamics of both the geometry and the appearance in the synthesized videos.

\begin{figure*}[t]
\centering
\includegraphics[width=\linewidth]{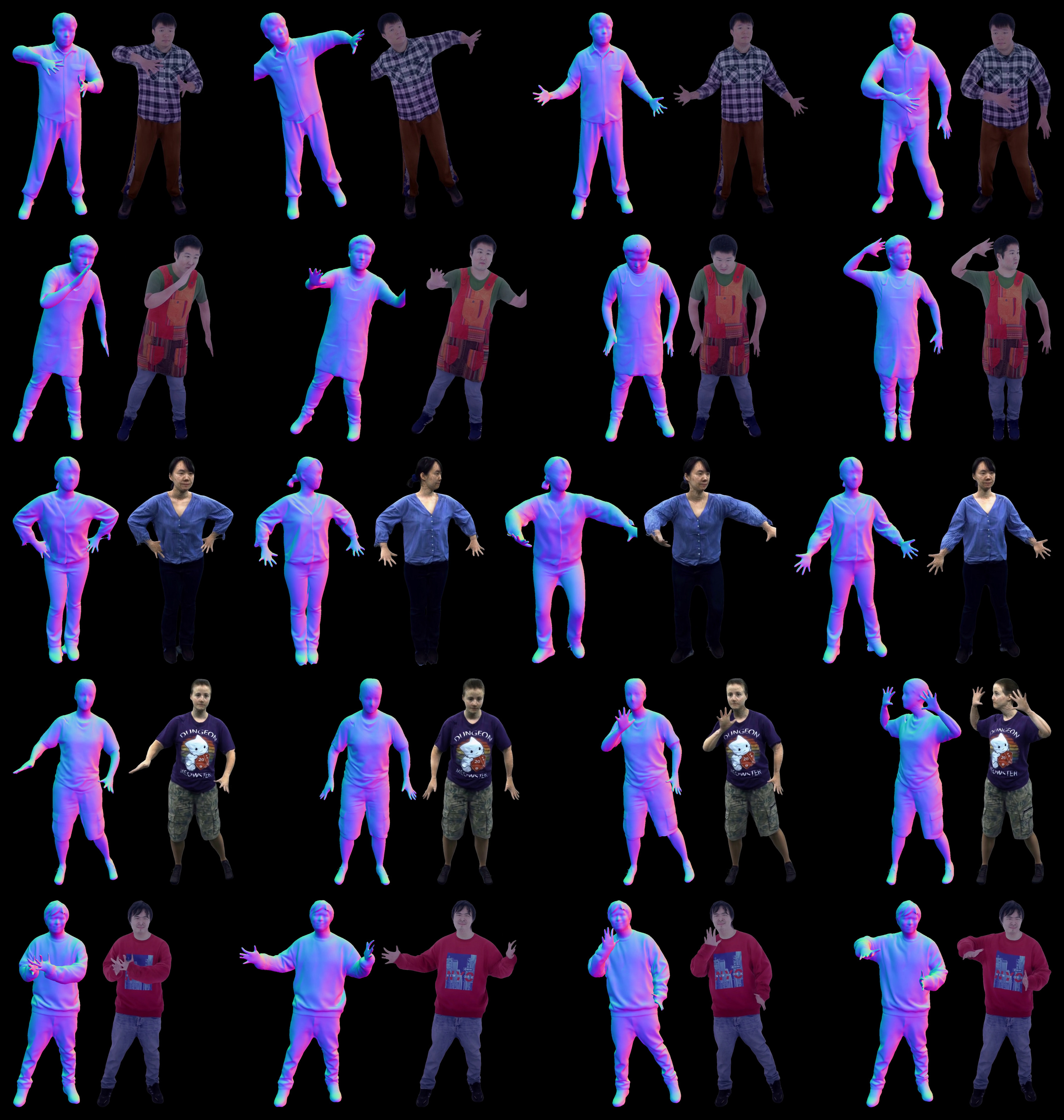}
\caption{
\textbf{Qualitative Results on Training Sequences.} For each frame, we show the geometry (left) and the rendering (right) of our avatar driven by a motion of our training motion library.
Our avatar preserves the detailed, motion-dependent dynamics of both the geometry and the appearance.
Please \textbf{Zoom-in} to better observe the details.
}
\label{fig:supp_train_qual}
\end{figure*}

\section{Limitations and Future Work}
\label{sec:supp_limitations}

The current method has three major limitations: the finite generated training data limits the robustness under out-of-distribution poses, the fixed template mesh cannot represent topological changes of the clothing, and the learned appearance cannot be relit under novel illumination.
In the future, we will explore topology-aware non-rigid tracking~\cite{jiang2025topology} and relightable avatars with diffusion-based relighting models~\cite{jin2024neural,zhang2025scaling}.

\end{document}